\documentclass[letterpaper]{article}
\ifdefined\pdfminorversion\pdfminorversion=7\relax\fi
\PassOptionsToPackage{numbers,sort&compress}{natbib}
\usepackage[preprint]{neurips_2026}
\usepackage[utf8]{inputenc}
\usepackage[T1]{fontenc}
\usepackage{courier}
\usepackage{graphicx}
\usepackage{booktabs,tabularx,longtable}
\usepackage{amsmath,amssymb}
\usepackage{algorithm,algorithmic}
\usepackage{xcolor,tcolorbox}
\usepackage{placeins}
\usepackage{microtype}
\usepackage[hidelinks]{hyperref}

\definecolor{PromptBack}{RGB}{246,248,250}
\definecolor{PromptTitle}{RGB}{229,235,241}
\definecolor{PromptFrame}{RGB}{128,142,155}
\newtcolorbox{promptbox}[1]{
  colback=PromptBack,
  colframe=PromptFrame,
  colbacktitle=PromptTitle,
  coltitle=black,
  title={#1},
  fonttitle=\bfseries\small,
  boxrule=0.45pt,
  arc=1.2mm,
  left=4pt,
  right=4pt,
  top=3.5pt,
  bottom=3.5pt,
  toptitle=2.5pt,
  bottomtitle=2.5pt,
  titlerule=0.35pt,
  before skip=5pt,
  after skip=6pt
}
\newcounter{pseudoline}
\newcommand{\pseudoline}[2]{%
  \stepcounter{pseudoline}\arabic{pseudoline}: &
  \hangindent=#1em\relax\hspace*{#1em}#2\tabularnewline}
\newcommand{\promptrole}[1]{\textsf{\scriptsize\bfseries #1}\hspace{0.55em}}

\title{VLMark: Vision-Language Guided Geometry Grounding for Cross-Domain Facial Landmark Detection}

{\author{
 Zhoujun Ying \\
  State Key Lab of CAD\&CG \\
  Zhejiang University \\
  \texttt{12521245@zju.edu.cn} \\
  \And
  Qing Chang \\
  State Key Lab of CAD\&CG \\
  Zhejiang University \\
   \texttt{12321115@zju.edu.cn} \\
  \And
  Linzhou Li \\
  State Key Lab of CAD\&CG \\
  Zhejiang University \\
  \texttt{linzhouli@zju.edu.cn} \\
  \AND
  Jiahao Geng \\
  Faceunity Inc. \\
  Hangzhou, China \\
  \texttt{jiahaogeng@outlook.com} \\
  \And
  Qiming Hou \\
  State Key Lab of CAD\&CG \\
  Zhejiang University \\
   \texttt{hqm03ster@gmail.com} \\
  \And
  Yao-Xiang Ding\thanks{Corresponding authors.} \\
  State Key Lab of CAD\&CG \\
  Zhejiang University \\
  \texttt{dingyx.gm@gmail.com} \\
  \AND
  Zhong Ren$^*$ \\
  State Key Lab of CAD\&CG \\
  Zhejiang University \\
  \texttt{renzhong@zju.edu.cn} \\
}}

\begin{document}

\maketitle

\begin{abstract}
Facial landmark detectors achieve high accuracy within their training domains, but they often degrade under unseen changes in facial appearance and geometry. Existing cross-domain solutions typically address this issue through target-domain supervision, adaptation, or synthetic data generation, which limits their applicability in zero-shot scenarios. We explore an alternative direction: using the broad visual knowledge of Vision-Language Models (VLMs) to enhance a specialist landmark detector without target-domain fine-tuning. We propose VLMark, a VLM-guided grounding framework that bridges coarse facial geometry from a fine-tuned VLM and pixel-level evidence from the pretrained detector. The VLM provides a coarse landmark prediction, which is stabilized across equivalent image presentations and selectively grounded through the detector's coordinate or heatmap predictions. This enables the detector to preserve precise localization while benefiting from transferable structural knowledge. Experiments on 300W, COFW, ArtFace, and CariFace demonstrate consistent improvements across landmark protocols and detector architectures. With the same decoding parameters on both targets, VLMark reduces NME relative to STAR by 12.0\% on ArtFace and 11.0\% on CariFace, showing that VLM-based geometric guidance can effectively improve landmark localization under severe appearance and shape changes.
Code: \url{https://github.com/Tony-yzj/VLMark}.
\end{abstract}

\section{Introduction}

Facial landmark detectors have achieved strong localization accuracy on standard benchmarks by learning effective appearance and shape priors from large-scale facial datasets \citep{wu2018lab,wang2019awing,kumar2020luvli,xia2022slpt,li2022dtld,zhou2023star}. However, their performance often deteriorates when encountering unseen facial styles or shapes, such as artistic portraits and caricatures \citep{yaniv2019face,sindel2022artfacepoints,liang2024cfw,li2024multidomain}. Cross-domain degradation can arise from a mismatch between visible local evidence and shape priors learned from the source domain. The detector may still respond to facial boundaries and textures, yet over-rely on its source-domain shape prior when organizing them, producing landmarks that are locally plausible but globally biased.

Existing cross-domain approaches alleviate this issue by adapting landmark detectors to target distributions using target-domain annotations, unlabeled target images, style transfer, or synthetic training data \citep{yaniv2019face,sindel2022artfacepoints,liang2024cfw,li2024multidomain}. These strategies can reduce domain discrepancy when target-specific resources are available, but still depend on additional data, generation, or optimization for each target domain. This dependence limits their use in zero-shot transfer.

\begin{figure}[t]
\centering
\includegraphics[width=\linewidth]{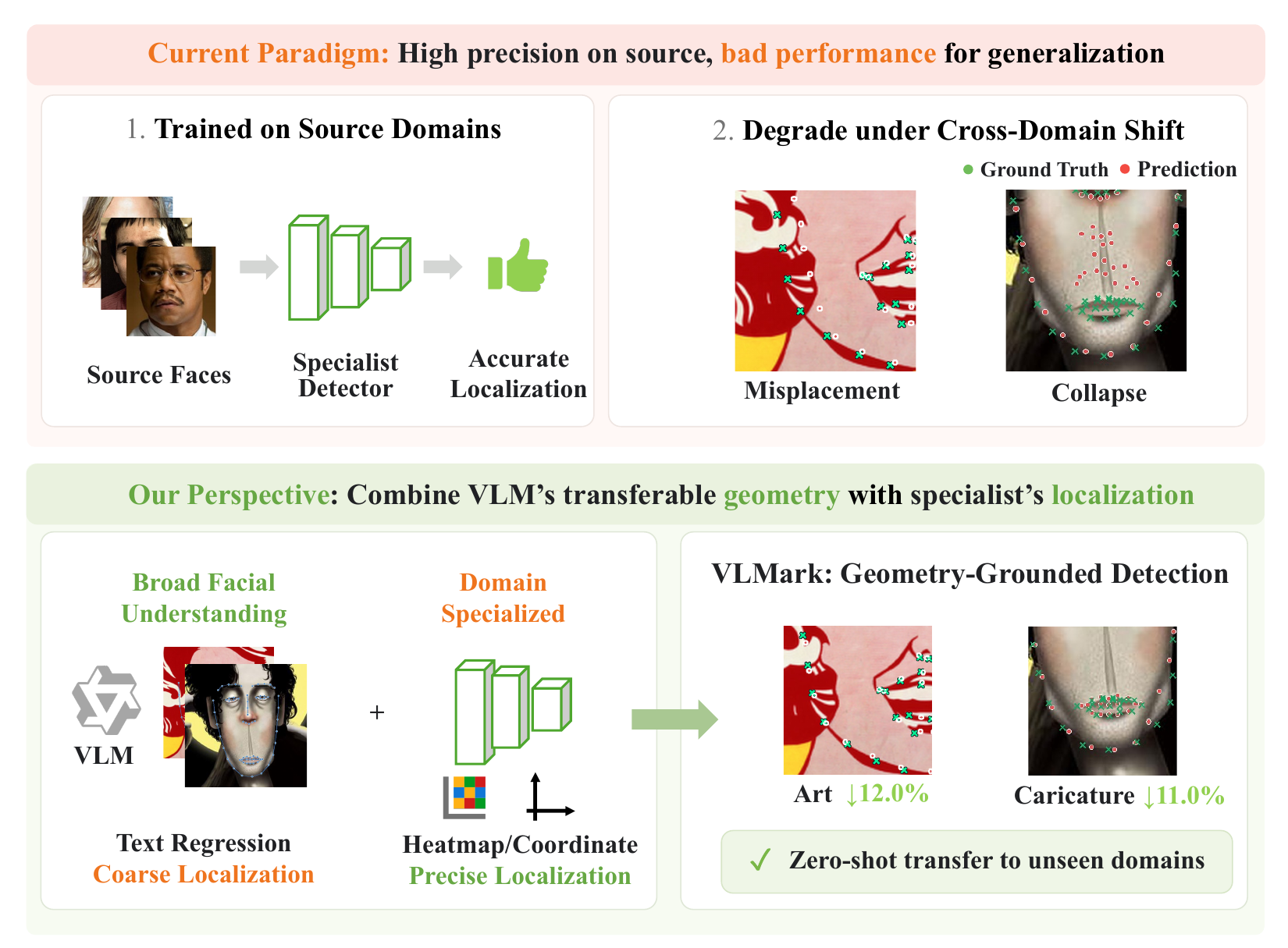}
\caption{Motivation of VLMark. Specialist detectors are precise in-domain but degrade under artistic and caricature shifts, for which existing methods often require target adaptation. VLMark combines transferable VLM geometry with specialist localization for zero-shot detection. Red/green marks denote predictions/ground truth.}
\label{fig:core-insight}
\end{figure}

VLMs offer a promising alternative because their visual understanding extends beyond task-specific landmark supervision. Large-scale multimodal pretraining enables them to capture semantic facial cues and spatial relationships across diverse domains \citep{bai_qwen3vl_2025,liu_llava_2023}. Recent studies have introduced language descriptions and spatial prompts into keypoint localization and visual grounding \citep{weinman_descriptive_2023,wang_locllm_2024,tang_vpp_2025}. However, exact pixel localization remains difficult for general-purpose VLMs. They encode images as patch-level visual tokens and often emit coordinates autoregressively through a language interface. The patch granularity of the visual representation and the discrete output sequence are both mismatched with continuous pixel geometry \citep{groma_2024,getok_2026}. The remaining challenge is to exploit transferable VLM geometry without giving up the pixel precision of a specialist landmark detector. Figure~\ref{fig:core-insight} summarizes this complementarity and motivates grounding transferable VLM geometry through specialist localization.

Our key insight is that VLMs and specialist landmark detectors provide \textbf{complementary but incomplete} views of facial geometry, especially under domain shift. The detector remains strongly grounded in image pixels, but it can over-rely on a source-domain shape prior when interpreting local evidence. The VLM provides a more \textbf{transferable landmark prediction}, but its coordinates lack the precision required for accurate localization. These complementary strengths suggest a clear division of roles: the VLM guides facial structure, while the detector retains control over final pixel placement.

Based on this insight, we propose \textbf{VLMark}, a VLM-guided grounding framework for facial landmark detection with zero-shot transfer to unseen domains. A fine-tuned VLM landmark predictor first produces a coarse landmark prediction, which is stabilized across geometry-preserving image presentations. A complementary facial-state predictor identifies facial regions that may require additional guidance. VLMark then selects regionally compatible guidance and grounds it in the specialist detector's coordinate or heatmap representation. For contour landmarks, direction-aware landmark decoding emphasizes VLM guidance along the contour normal while retaining the detector's localization along the tangent. This separation allows transferable VLM geometry to guide the overall contour shape while the specialist detector retains control over exact landmark placement.

Experiments on 300W, COFW, ArtFace, and CariFace~\citep{sagonas2013300w,burgos2013robust,yaniv2019face,cai2020caricature} show consistent gains across source-domain and cross-domain benchmarks, with the largest improvements on unseen artistic and caricature faces. Directional analyses further support the complementarity between VLM guidance and detector localization without requiring target-domain adaptation.

Our contributions are summarized as follows:

\begin{itemize}
\item We introduce a new perspective for zero-shot cross-domain facial landmark detection: leveraging the transferable geometric understanding of VLMs to complement the pixel-level evidence of specialist landmark detectors.

\item We propose VLMark, a VLM-guided geometry grounding framework that stabilizes coarse VLM facial geometry and selectively uses it to guide specialist landmark predictions, without target-domain training or adaptation.

\item Experiments on real, artistic, and caricature faces demonstrate consistent improvements across landmark protocols and detector architectures, with larger gains under unseen appearance and shape shifts.

\end{itemize}

\section{Related Work}

\subsection{Facial Landmark Detection}

Facial landmark detectors localize points through coordinate regression or dense heatmaps. Coordinate methods improve structural coherence with robust losses, graph relations, local-patch transformers, and cascaded refinement \citep{feng2018wing,lin2021sdfl,xia2022slpt,li2022dtld,yu_helpnet_2025}. Heatmap methods preserve spatial evidence and reduce ambiguity through boundary supervision, uncertainty modeling, semantic constraints, and dynamic aggregation \citep{wu2018lab,wang2019awing,kumar2020luvli,zhou2023star,wan2024dsat,yang_heatmap_2025}. Both are highly accurate in-domain, yet learn facial geometry from source labels. Under appearance and shape shifts, plausible local responses may still follow a biased source prior.

Prior work mitigates source-domain bias through detector training with augmented or multi-domain data. FoA and ArtFacePoints address artistic faces, MDMD shares semantics across domains, CFW learns conditional warping, and MDFLD uses synthetic multi-domain supervision~\citep{yaniv2019face,sindel2022artfacepoints,ferman2022mdmd,liang2024cfw,li2024multidomain}. TUFA studies a related but distinct setting: transfer across landmark definitions~\citep{xia2025tufa}. \textbf{While these methods primarily improve transfer through training-time strategies, VLMark uses geometry from a source-tuned VLM to guide a frozen specialist detector at inference, without target-domain fine-tuning.}

\subsection{Vision-Language Models for Keypoint Grounding}

Recent work extends VLMs to keypoint localization. Descriptive attributes associate keypoints with semantic parts, LocLLM generates coordinates through language, and spatial prompts improve grounding \citep{weinman_descriptive_2023,wang_locllm_2024,tang_vpp_2025}. These methods transfer part-level spatial knowledge, but patch-level encoding and autoregressive outputs limit pixel precision \citep{groma_2024,getok_2026}. SegAgent addresses this precision gap in segmentation by coupling a VLM with specialist pixel tools \citep{zhu_segagent_2025}. For facial landmarks, VLMark uses VLM-predicted geometry to guide pixel-accurate localization by a specialist detector.

\section{Method}

\begin{figure}[t]
\centering
\includegraphics[width=\linewidth]{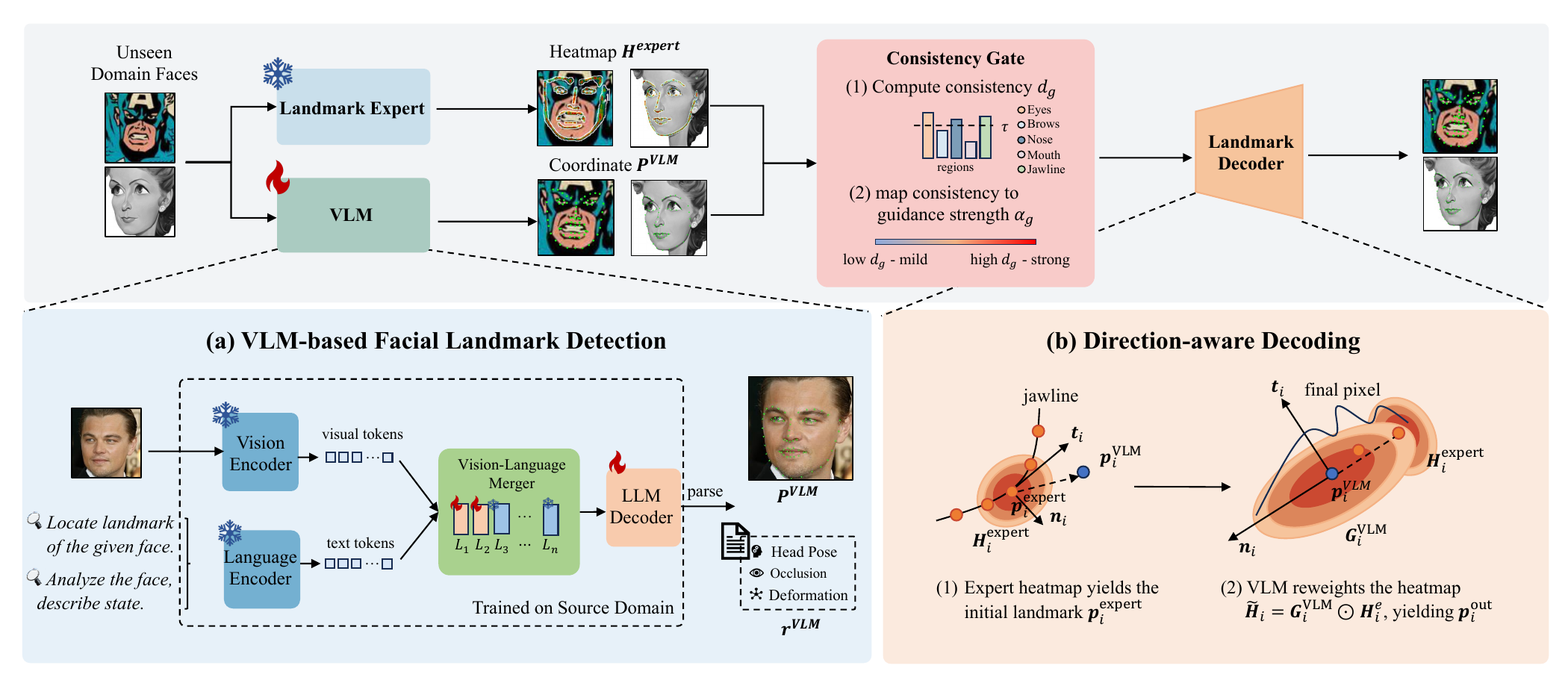}
\caption{Overview of VLMark. (a) VLM-based facial landmark detection produces a landmark prediction and a structured facial-state prediction, while a specialist detector provides precise localization. The consistency gate selects where and how strongly VLM guidance is applied. (b) Direction-aware decoding grounds the selected guidance in detector coordinates or heatmaps, emphasizing VLM geometry along contour normals and detector evidence along tangents. Snowflakes and flames denote frozen and trainable components.}
\label{fig:pipeline}
\end{figure}

Figure~\ref{fig:pipeline} illustrates the overall pipeline. Given a face image $I$, VLMark obtains a landmark prediction and a structured facial-state prediction from fine-tuned Qwen3-VL predictors~\citep{bai_qwen3vl_2025}, together with landmark coordinates or heatmaps from a specialist landmark detector. The consistency gate first evaluates whole-face disagreement between the VLM and expert predictions. When disagreement is substantial, the facial-state predictor identifies candidate internal regions for further examination. Local agreement then determines whether stronger VLM guidance is applied to these regions. Finally, direction-aware decoding grounds the selected guidance in the detector's native representation to produce the final landmarks.

\subsection{VLM-Based Facial Landmark Detection}

As shown in Figure~\ref{fig:pipeline}(a), VLMark employs two fine-tuned VLM predictors to capture complementary aspects of the input face. The VLM landmark predictor expresses the model's implicit structural understanding as an ordered landmark prediction, while the facial-state predictor summarizes pose, crop status, and regional difficulty. At inference time, predictions from the original and mirrored images are aggregated for stability. Together, these outputs are used by the consistency gate and direction-aware landmark decoder.

\subsubsection{VLM Landmark Prediction}

The VLM's understanding of facial structure is implicit and cannot directly guide the landmark detector. We therefore express it through the task-defined landmark prediction rather than introducing a separate structural representation. This choice provides a concise and anatomically meaningful description of facial shape and matches the landmark representation used by the detector. For a protocol $\Pi$ containing $L$ landmarks, the VLM landmark predictor is fine-tuned on annotated source-domain faces and generates all points in the prescribed order. We denote its output by $P_v\in\mathbb{R}^{L\times2}$ and use protocol-specific predictors for the 68-point and 29-point settings.

Although $P_v$ follows the task output format, it provides a coarse estimate that can be used to initialize landmark positions. Coordinates generated through the autoregressive language decoder are less suited to exact pixel localization, but still retain useful information about facial proportions, component arrangement, and overall shape. This prediction remains informative across changes in facial appearance and shape.

\subsubsection{Facial-State Prediction}

An ordered landmark layout captures facial geometry but omits image-level information about pose, crop, boundary visibility, and local ambiguity. To provide this complementary information, we fine-tune a facial-state predictor on teacher-generated structured annotations and instruct it to describe the input face without producing landmark coordinates. Its output, denoted by $r_v$, is a structured facial-state prediction defined by our annotation schema.

\subsubsection{VLM Geometry Aggregation}

The facial landmark configuration remains unchanged under geometry-preserving transformations, but VLM coordinates can vary with how the same face is presented. Directly using a single output would allow presentation-specific variation to propagate into the subsequent grounding stage. We therefore query the VLM landmark predictor with a fixed transformation set $\mathcal{T}=\{T_k\}_{k=1}^{K}$ and retain the structure shared across its outputs. Our main setting uses the original image and its horizontal mirror. Each valid prediction $P_v^{(k)}$ is mapped back to the original coordinate frame and landmark order, including restoration of the mirror-induced index permutation.

We then aggregate the aligned predictions using a landmark-wise coordinate median:
\[
\bar{P}_v
=
\operatorname*{Median}_{T_k\in\mathcal{T}}
T_k^{-1}\!\left(P_v^{(k)}\right).
\]
The aggregated VLM prediction $\bar{P}_v$ suppresses presentation-dependent coordinate variation while retaining the facial structure shared across views. This prediction and the facial-state prediction are passed to the consistency gate together with the detector output.

\subsection{Specialist Landmark Detector}

VLMark uses a pretrained landmark detector for precise landmark localization. The detector remains frozen and serves as the landmark expert in the VLMark pipeline. Given a face crop $I$, the expert either predicts landmark coordinates $P_e$ directly or produces landmark heatmaps $H_e$, which its native decoder maps to $P_e$. We retain $H_e$ when available. The consistency gate compares the two landmark predictions in coordinate space. Accepted guidance is then applied through the expert's coordinate or heatmap representation without modifying or retraining it.

\subsection{Geometry Consistency Gate}

VLMark now has two landmark configurations for the same face: the aggregated VLM prediction and the expert prediction. Applying uniform VLM guidance is undesirable. When the configurations are already close, a large update adds localization noise with little structural benefit. For target-domain inputs, substantial disagreement can instead expose a mismatch between the expert's source-domain shape prior and the transferable VLM geometry. These cases require stronger structural guidance rather than its suppression. VLMark therefore introduces a consistency gate to determine both the strength and the spatial extent of VLM guidance.

Let $\bar P_v=\{\bar{\mathbf p}_i^v\}_{i=1}^{L}$ and $P_e=\{\mathbf p_i^e\}_{i=1}^{L}$ denote the aggregated VLM prediction and expert prediction. The landmark protocol partitions the points into semantic regions with index sets $\mathcal I_g$. Their normalized regional disagreement is
\[
d_g=
\frac{1}{|\mathcal{I}_g|\,s_{\Pi}(P_e)}
\sum_{i\in\mathcal{I}_g}
\left\|
\mathbf{p}_i^e-\bar{\mathbf{p}}_i^v
\right\|_2,
\]
where $s_{\Pi}(P_e)$ is the facial scale specified by landmark protocol $\Pi$. We compute $d_f$ analogously over all landmarks to measure whole-face disagreement, whereas $d_g$ measures disagreement within each semantic region. Together, these two scores determine the strength and spatial extent of VLM guidance, represented by $z_g\in\{\mathrm{none},\mathrm{mild},\mathrm{strong}\}$. When $d_f<\tau_f$, VLMark uses the initial landmark prediction without further refinement.

When $d_f\geq\tau_f$, the disagreement may indicate a global shape mismatch, particularly along the jawline. However, individual internal features may still be accurately localized by the expert. The facial-state predictor therefore identifies potentially challenging internal regions for further examination. Stronger VLM guidance is applied to each nominated region only when its regional disagreement satisfies $d_g\leq\tau_g$, avoiding unreliable corrections to locally inconsistent predictions.

\subsection{Direction-Aware Landmark Decoding}

The consistency gate determines how VLM guidance is applied across facial regions, but the coarse VLM coordinates may still lack pixel-level precision. Direction-aware decoding therefore incorporates the selected guidance while preserving the expert's localization evidence (Fig.~\ref{fig:pipeline}(b)). The decoder starts from the initial prediction and updates only landmarks in the selected regions. All other landmarks keep their initial coordinates.

For heatmap guidance, $z_g$ sets the interpolation weight used to compute the anchor for landmark $i$ in region $g$:
\[
\mathbf a_i
=\mathbf p_i^e+\alpha(z_g)
\left(\bar{\mathbf p}_i^v-\mathbf p_i^e\right),
\]
where $0<\alpha(\text{mild})<1$ and $\alpha(\text{strong})=1$. The anchor is the center of the heatmap prior, not the final landmark coordinate.

We construct the local frame from a unit tangent $\mathbf t_i$, estimated from neighboring expert landmarks, and its normal $\mathbf n_i$. The normal component shifts the contour itself, whereas the tangential component adjusts landmark placement along the contour. VLMark therefore assigns stronger VLM guidance to the normal direction while retaining greater expert control along the tangent.

For a coordinate-based expert, let $\mathbf p_i^{\mathrm{init}}$ be the initial coordinate of a selected landmark. The decoder weights the normal and tangential components of $\boldsymbol{\Delta}_i=\mathbf p_i^{\mathrm{init}}-\mathbf p_i^e$:
\[
\mathbf{p}_i^{\mathrm{out}}
=
\mathbf{p}_i^e
+
\lambda_{\perp}
\langle\boldsymbol{\Delta}_i,\mathbf{n}_i\rangle\mathbf{n}_i
+
\lambda_{\parallel}
\langle\boldsymbol{\Delta}_i,\mathbf{t}_i\rangle\mathbf{t}_i,
\]
where $\lambda_{\perp}>\lambda_{\parallel}$. No additional decoding is required.

For a heatmap-based expert, directly adopting the anchor would discard its dense pixel evidence. VLMark instead conditions the original heatmap $H_i^e$ with an anchor-centered anisotropic prior. Let $\delta_{i,\perp}(\mathbf{x})=\langle\mathbf{x}-\mathbf a_i,\mathbf n_i\rangle$ and $\delta_{i,\parallel}(\mathbf{x})=\langle\mathbf{x}-\mathbf a_i,\mathbf t_i\rangle$:
\[
G_i(\mathbf{x})
 =\exp\!\left[-\frac{\beta}{2}\left(
\frac{\delta_{i,\perp}(\mathbf{x})^2}{\rho_{\perp}^2}
+\frac{\delta_{i,\parallel}(\mathbf{x})^2}{\rho_{\parallel}^2}
\right)\right].
\]
Within a local window $\Omega_i$ centered at the expert prediction, the expert heatmap and structural prior define
\[
\begin{aligned}
\widetilde H_i(\mathbf x)
&=H_i^e(\mathbf x)G_i(\mathbf x)
\mathbb{1}[\mathbf x\in\Omega_i],\\
\mathbf p_i^{\mathrm{out}}
&=\operatorname{softargmax}_{\mathbf x}\widetilde H_i(\mathbf x).
\end{aligned}
\]
Here $\beta$ controls the prior strength. Since a smaller radius imposes a tighter constraint, $\rho_{\perp}<\rho_{\parallel}$ gives the VLM stronger normal control while leaving tangential placement to the expert heatmap. Internal facial components use the isotropic special case. The local window $\Omega_i$ bounds the update, and a degenerate conditioned heatmap falls back to $\mathbf p_i^e$.

\section{Experiments}

\subsection{Experimental Setup}

\paragraph{Datasets}
We evaluate within-domain performance on 300W~\citep{sagonas2013300w} and COFW~\citep{burgos2013robust}, and cross-domain generalization on ArtFace~\citep{yaniv2019face}, CariFace~\citep{cai2020caricature}, and FSW~\citep{yang2014fsw}. We evaluate all 450 annotated face sketches in FSW. 300W uses 68 landmarks and its standard 3,148/689 split, with 554 common and 135 challenging test images. COFW uses 29 landmarks and the standard 1,345/507 split. ArtFace comprises 160 annotated artworks and tests appearance shift, whereas CariFace tests geometric exaggeration using its 6,240/1,560 split. Zero-shot evaluation uses only the CariFace test set. We additionally construct facial-state annotations for 200 distinct images from the 300W training split using teacher-generated and manually curated labels under a fixed schema. Each record describes pose, crop status, boundary and symmetry risks, and difficult facial regions used to train the facial-state predictor.

\paragraph{Evaluation Metrics}
We use normalized mean error (NME) as the primary metric:
\[
\mathrm{NME}(\hat{P},P)=
\frac{100}{K d_{\mathrm{norm}}}\sum_{i=1}^{K}\|\hat{\mathbf{p}}_i-\mathbf{p}_i\|_2 .
\]
Here $K$ is the number of landmarks and $d_{\mathrm{norm}}$ is the protocol-specific scale. We use outer-eye distance for 300W, ArtFace, CariFace, and FSW, and report both outer-eye and pupil-center normalization for COFW.

We use FR$_{10\%}$ and AUC$_{10\%}$ as secondary measures. FR$_{10\%}$ is the fraction of images above 10\% NME, while
\[
\mathrm{AUC}_{10\%}=\frac{1}{10}\int_0^{10}\mathrm{CED}(t)\,dt .
\]
Here $\mathrm{CED}(t)$ is the fraction of images with NME at most $t$. Both metrics capture tail failures beyond mean NME.

\paragraph{Implementation Details}
Experiments use one NVIDIA GeForce RTX 4090. Both predictors adapt Qwen3-VL-4B-Instruct~\citep{bai_qwen3vl_2025} with LoRA~\citep{hu_lora_2022}. The landmark adapters use rank 32, alpha 64, and dropout 0.05. We evaluate the 68-point and 29-point checkpoints saved at optimizer steps 39,000 and 13,460, respectively. The facial-state predictor is fine-tuned with LoRA for 300 steps on 200 distinct images from the 300W training split, using automatically generated and manually curated annotations. This training primarily aligns the model with the structured facial-state output format. For this single-stage run, we set the LoRA rank to 16, alpha to 32, dropout to 0.05, and the initial learning rate to $2\times10^{-6}$. STAR~\citep{zhou2023star} remains frozen, using its released 300W and COFW weights within domain and the 300W weights cross-domain.
300W and COFW retain their source-domain settings. For ArtFace, CariFace, and FSW, we retain each benchmark's crop and apply the same decoding parameters after mapping predictions to the original image frame. Strong guidance uses a global threshold of $0.06$. Source-domain jaw guidance additionally requires regional disagreement below $0.12$; cross-domain decoding re-decodes the jaw and admits selected internal regions below $0.06$. The coordinate interface uses $(\lambda_{\perp},\lambda_{\parallel})=(0.75,0.50)$. Heatmap decoding uses normal/tangent radii of 5/10 pixels, prior weight $0.7$, and a 32-pixel window.

\begin{table}[t]
\centering
\caption{Within-dataset comparison on 300W and COFW. H, C, and H/C denote heatmap regression, coordinate regression, and methods combining both signal types, respectively. Baselines are published results; VLMark uses the corresponding released STAR expert. NME and FR$_{10\%}$ are percentages. ``--'' denotes an unreported normalization protocol.}
\label{tab:source_domain}
\small
\setlength{\tabcolsep}{2.4pt}
\renewcommand{\arraystretch}{1.08}
\begin{tabularx}{\linewidth}{@{}>{\raggedright\arraybackslash}Xlccccccc@{}}
\toprule
& & \multicolumn{3}{c}{300W (Inter-Ocular)} & \multicolumn{2}{c}{COFW (Inter-Ocular)} & \multicolumn{2}{c}{COFW (Inter-Pupil)} \\
\cmidrule(lr){3-5}\cmidrule(lr){6-7}\cmidrule(lr){8-9}
Method & Type & Full$\downarrow$ & Common$\downarrow$ & Challenging$\downarrow$ & NME$\downarrow$ & FR$_{10\%}\downarrow$ & NME$\downarrow$ & FR$_{10\%}\downarrow$ \\
\midrule
LAB & H & 3.49 & 2.98 & 5.19 & 3.92 & 0.39 & -- & -- \\
AWing & H & 3.07 & 2.72 & 4.52 & -- & -- & 4.94 & 0.99 \\
HIH & H & 3.09 & 2.65 & 4.89 & 3.21 & \textbf{0.00} & 4.63 & 0.39 \\
ADNet & H & 2.93 & 2.53 & 4.58 & -- & -- & 4.68 & 0.59 \\
STAR & H & 2.87 & 2.52 & 4.32 & 3.21 & \textbf{0.00} & 4.62 & 0.79 \\
DSAT & H & 2.86 & \textbf{2.41} & 4.25 & \textbf{2.57} & \textbf{0.00} & 4.74 & \textbf{0.00} \\
Heatmap w/o Soft-Argmax & H & 2.87 & 2.53 & 4.27 & -- & -- & 4.58 & 0.79 \\
\midrule
Wing & C & 3.38 & 2.93 & 5.23 & -- & -- & 5.44 & 3.75 \\
SDFL & C & 3.28 & 2.88 & 4.93 & 3.63 & \textbf{0.00} & -- & -- \\
SLPT & C & 3.17 & 2.75 & 4.90 & 3.32 & \textbf{0.00} & 4.79 & 1.18 \\
DSLPT & C & 2.98 & 2.57 & 4.69 & 3.31 & \textbf{0.00} & 4.77 & 0.79 \\
HeLPNet & H/C & 2.93 & 2.54 & 4.54 & 3.24 & 0.20 & 4.67 & 0.79 \\
\midrule
\textbf{VLMark} & H/C & \textbf{2.82} & 2.48 & \textbf{4.23} & 3.16 & \textbf{0.00} & \textbf{4.55} & 0.79 \\
\bottomrule
\end{tabularx}
\end{table}

\subsection{Comparison with State-of-the-Art Methods}

\paragraph{Source-Domain Comparison}
Within-domain evaluation tests whether VLM guidance remains useful when the expert is already strong. Table~\ref{tab:source_domain} gives a unified comparison on 300W and COFW using representative published baselines~\citep{wan2024dsat,yu_helpnet_2025,yang_heatmap_2025}. VLMark improves the released STAR expert from 2.87 to 2.82 NME on 300W and from 3.21 to 3.16 on COFW. These gains are modest relative to the cross-domain results below, consistent with the expert already receiving reliable local evidence in its training distribution. The improvement under the 29-point COFW protocol further shows that the framework is not tied to the 68-point layout.

\paragraph{Cross-Domain Comparison}
Table~\ref{tab:crossdomain} compares methods on targets not used in their training or adaptation. STAR and VLMark use only 300W landmark supervision. FoA~\citep{yaniv2019face} stylizes 300W with WikiArt, whereas ArtFacePoints~\citep{sindel2022artfacepoints} also uses labeled artworks. We report both CFW-SLPT checkpoints on FSW, which neither uses for adaptation.

With the same decoding parameters on all three targets, VLMark reduces NME relative to STAR by 12.0\% on ArtFace, 11.0\% on CariFace, and 4.6\% on FSW. The gain is largest on artistic portraits and caricatures but extends to sketches: on FSW, the paired NME reduction is 0.162 points.

\begin{table}[t]
\centering
\caption{Cross-domain generalization of facial landmark detectors. We compare cross-domain methods and report STAR with and without VLMark to measure the gain from VLM guidance on the same detector. Lower outer-eye NME (\%) is better. For CFW-SLPT, a dash means that the checkpoint was adapted using unlabeled images from that dataset, so we do not report its result there.}
\label{tab:crossdomain}
\small
\begin{tabularx}{\linewidth}{@{}l>{\raggedright\arraybackslash}Xrrr@{}}
\toprule
Method & Landmark training resources & ArtFace (160) & CariFace (1,560) & FSW (450) \\
\midrule
STAR & 300W & 4.41 & 8.02 & 3.52 \\
FoA & 300W + WikiArt style transfer & 4.61 & 8.24 & 4.30 \\
ArtFacePoints & 300W (stylized) + labeled artworks & 5.99 & 12.61 & 4.75 \\
CFW-SLPT & 300W + unlabeled CariFace & 3.97 & --- & 3.92 \\
CFW-SLPT & 300W + unlabeled ArtFace & --- & 8.70 & 4.61 \\
\midrule
\textbf{VLMark (STAR)} & 300W & \textbf{3.88} & \textbf{7.14} & \textbf{3.36} \\
\bottomrule
\end{tabularx}
\end{table}

\subsection{Directional Complementarity}

\begin{table}[t]
\centering
\caption{Directional-role analysis on cross-domain NME (\%); lower is better.}
\label{tab:directional_complementarity}
\small
\setlength{\tabcolsep}{2.0pt}
\renewcommand{\arraystretch}{1.04}
\begin{tabular*}{\linewidth}{@{\extracolsep{\fill}}llcc@{}}
\toprule
VLM $\perp$ guide & Expert $\parallel$ support & ArtFace & CariFace \\
\midrule
Strong & Limited & 3.929 & 7.149 \\
Weak & Limited & 3.946 & 7.203 \\
Weak & Free & 3.901 & 7.167 \\
Strong & Free & \textbf{3.884} & \textbf{7.119} \\
\bottomrule
\end{tabular*}
\end{table}

Having established the cross-domain gains, we next examine the directional mechanism behind them. VLMark assigns VLM geometry to cross-contour correction and expert heatmaps to along-contour localization. A coordinate-level role reversal first supports this allocation: the intended VLM-normal and expert-tangent pairing improves NME by 0.274 on ArtFace and 0.268 on CariFace. Table~\ref{tab:directional_complementarity} then evaluates the same directional roles within the complete gated pipeline. Strong and weak VLM guidance denote smaller and larger $\rho_{\perp}$, while limited and free expert support denote smaller and larger $\rho_{\parallel}$. With the VLM normal constraint fixed, expanding expert tangential support from 5 to 10 pixels reduces NME from 3.929 to 3.884 on ArtFace and from 7.149 to 7.119 on CariFace. With tangential support fixed, stronger VLM normal guidance also improves both domains. The intended allocation, strong normal guidance with free tangential expert support, outperforms the reversed allocation by 0.061 NME on ArtFace and 0.083 on CariFace. The experiment therefore supports the complementary roles used by VLMark: the VLM constrains cross-contour geometry, while the expert heatmap retains greater freedom along the contour.

\subsection{Ablation Study}

\begin{table}[htbp]
\centering
\caption{Ablation of VLMark components. Full-set NME (\%); lower is better.}
\label{tab:ablation}
\small
\setlength{\tabcolsep}{3.4pt}
\renewcommand{\arraystretch}{1.00}
\begin{tabular*}{\linewidth}{@{\extracolsep{\fill}}lccc@{}}
\toprule
Variant & 300W & ArtFace & CariFace \\
\midrule
\multicolumn{4}{l}{\textit{(a) Observation controls}} \\
Expert, single view & 2.872 & 4.411 & 8.017 \\
Expert mirror TTA & 2.846 & 4.149 & 7.872 \\
VLM, single view & 3.761 & 4.857 & 8.032 \\
VLM mirror consensus & 3.422 & 4.373 & 7.385 \\
VLMark, single VLM view (original decoder) & 2.848 & 4.040 & 7.409 \\
\midrule
\multicolumn{4}{l}{\textit{(b) Landmark decoding}} \\
Fixed coordinate average (20\% VLM) & 2.832 & 4.437 & 7.615 \\
Gated initial prediction & 2.822 & 3.960 & 7.220 \\
$+$ jawline heatmap decoding & 2.822 & 3.894 & 7.140 \\
$+$ facial-state guidance (full VLMark) & \textbf{2.822} & \textbf{3.882} & \textbf{7.135} \\
\bottomrule
\end{tabular*}
\end{table}

\begin{figure}[t]
\centering
\includegraphics[width=\linewidth]{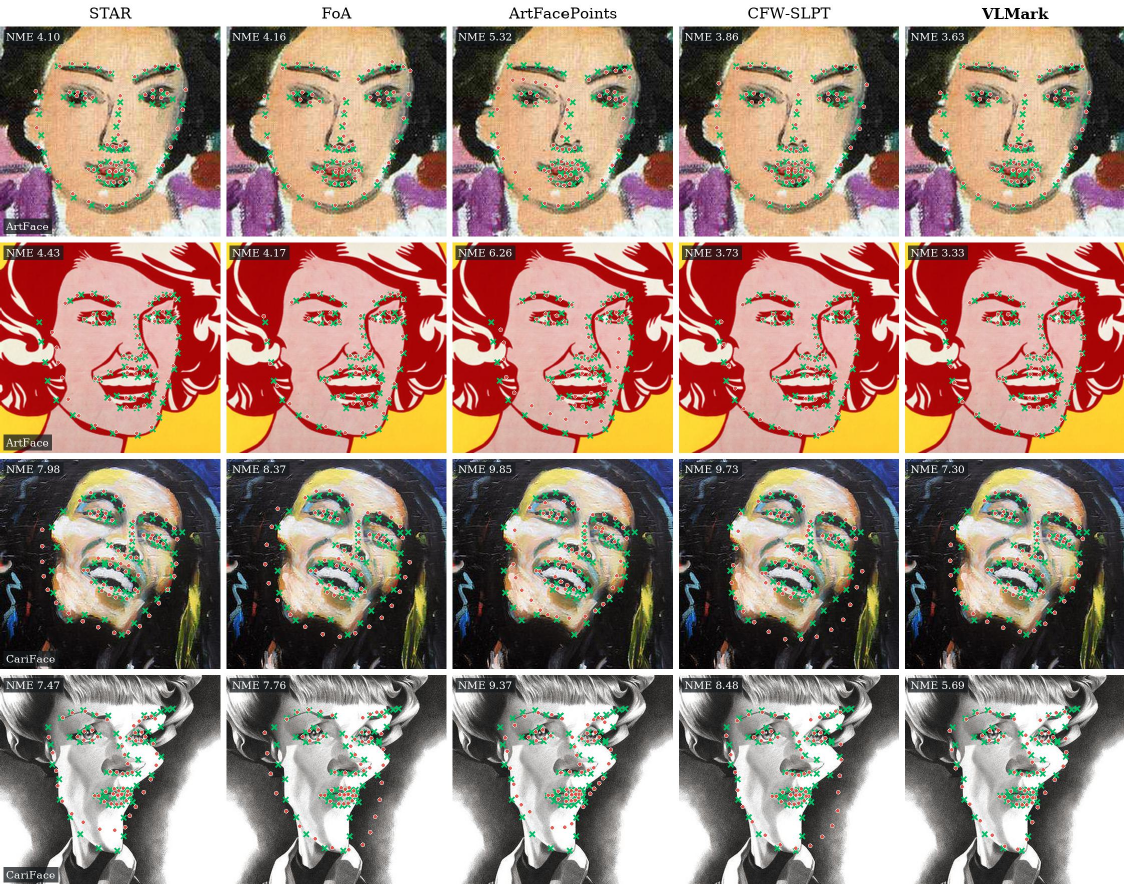}
\caption{Qualitative cross-domain comparison on identical crops. Red circles and green crosses denote predictions and ground truth, respectively. VLMark appears in the rightmost column, with NME reported for each prediction.}
\label{fig:crossdomain_qualitative}
\end{figure}

Table~\ref{tab:ablation} separates the effect of mirror aggregation in panel (a) from the effect of landmark decoding in panel (b). Panel (b) keeps the source-domain configuration on 300W and uses the shared cross-domain configuration of Table~\ref{tab:crossdomain} on ArtFace and CariFace. All rows use the complete test sets.

\paragraph{Observation controls}
Mirror consensus reduces the VLM-only NME by 0.339 on 300W, 0.484 on ArtFace, and 0.647 on CariFace. Even with two views, the VLM remains less precise than the expert on 300W. The single-view VLMark row uses the original decoder and is not a matched view-count comparison with panel (b).

\paragraph{Grounding components}
Rather than assigning the VLM a fixed 20\% weight at every landmark, the gated decoder uses disagreement to choose the initial prediction. This lowers NME from 4.437 to 3.960 on ArtFace and from 7.615 to 7.220 on CariFace. Directional heatmap decoding of the jawline brings a further reduction on both targets, to 3.894 and 7.140. Most of the cross-domain gain is therefore already present before facial-state guidance. Its additional effect is local: on the internal landmarks selected for correction, regional NME falls by 8.79\% on ArtFace and 1.15\% on CariFace, compared with full-face reductions of 0.012 and 0.005 NME points.

\subsection{Qualitative Analysis}

Figure~\ref{fig:crossdomain_qualitative} compares VLMark with the cross-domain baselines in Table~\ref{tab:crossdomain} on identical crops. VLMark attains the lowest NME in all displayed examples. On ArtFace, it remains aligned with outer contours and internal parts despite stylized colors and boundaries. On CariFace, it follows exaggerated jaw curvature while preserving the relative arrangement of the eyes, nose, and mouth. These cases show VLM geometry correcting global facial configuration while expert grounding preserves local placement.

\section{Discussion}

Extreme shape deformation and high-density landmark protocols expose the current limits of VLMark. On CariFace, it improves the zero-shot expert but still trails methods using extensive target-domain labels or target-specific synthetic data, indicating that geometry grounding alone cannot fully recover extreme caricature shape priors. On WFLW~\citep{wu2018lab}, the longer 98-point coordinate sequence increases omission and ordering errors, while denser contours demand finer localization than the current VLM token interface reliably provides.

\section{Conclusion}

Facial landmark detectors can remain responsive to local image evidence under domain shift while remaining constrained by a source-domain shape prior. We introduced VLMark, which uses a source-only fine-tuned VLM to provide transferable facial geometry and grounds this guidance through a frozen specialist detector. Experiments on 300W, COFW, ArtFace, and CariFace show consistent improvements, with larger gains on unseen artistic and caricature faces without target-domain training or adaptation. These results demonstrate that VLMs are most effective not as standalone pixel localizers, but as coarse geometry predictors that complement precise specialist localization.

\bibliographystyle{unsrtnat}
{\small\bibliography{references}}

\clearpage
\appendix
% !TeX root = main.tex
\section{Evaluation Setup and Experimental Comparisons}

\subsection{Datasets and Error Measures}

We evaluate within-domain localization on 300W and COFW and cross-domain transfer from 300W to ArtFace, CariFace, and FSW. Predictions are mapped from the evaluation crop to the original image frame before scoring. We follow the NME, FR10, and AUC10 definitions in the main paper. For regional NME, we average errors over the specified landmarks while retaining the same normalization distance.

\begin{center}
\small
\setlength{\tabcolsep}{4pt}
\begin{tabularx}{\linewidth}{@{}llrr>{\raggedright\arraybackslash}X@{}}
\toprule
Dataset & Evaluation & Test faces & Landmarks & Normalization and split \\
\midrule
300W & Within-domain & 689 & 68 & Outer-eye; 554 common / 135 challenging \\
COFW & Within-domain & 507 & 29 & Outer-eye and pupil-center, reported separately \\
ArtFace & Appearance shift & 160 & 68 & Outer-eye \\
CariFace & Shape shift & 1,560 & 68 & Outer-eye \\
FSW & Sketch transfer & 450 & 68 & Outer-eye; 442 distinct RGB images \\
\bottomrule
\end{tabularx}
\end{center}

For the 68-point protocol, the outer eye corners correspond to landmarks 36 and 45 in zero-based indexing. All reported NME values are averaged over annotated face instances.

\subsection{Purpose of Experimental Comparisons}

Our experiments examine VLMark from four complementary perspectives. Table~\ref{tab:source_domain} evaluates within-domain localization on 300W and COFW, where specialist detectors already achieve high accuracy. Table~\ref{tab:crossdomain} evaluates cross-domain transfer on ArtFace, CariFace, and FSW. All reported results use the same landmark protocol and error normalization within each target dataset. Most baselines supplement 300W with additional data or domain-specific augmentation. VLMark uses only 300W landmark supervision and is evaluated on all three targets without target-domain fine-tuning.

Table~\ref{tab:directional_complementarity} retains the original gating configuration and varies only the normal and tangential scales of the jawline prior. Table~\ref{tab:ablation} examines the contributions of prediction aggregation, consistency gating, heatmap grounding, and facial-state routing.
We also tested a simpler rule that gives the VLM less weight in regions where the two predictors disagree more. Under the original configuration, this rule yielded 4.220 NME on ArtFace and 7.848 on CariFace, compared with 3.884 and 7.118 for VLMark.

\paragraph{Cross-Domain Transfer with 300W Task Supervision}
We further evaluate cross-domain transfer with 300W as the common source of landmark supervision. FoA and ArtFacePoints are retrained on the 300W training split, retaining their original architectures and refinement stages. SLPT, HR-noSA, and STAR use their released 300W checkpoints. All methods are evaluated on the same target datasets using the 68-point protocol with outer-eye normalization.

\begin{table}[htbp]
\centering
\caption{Cross-domain transfer with 300W task supervision. We report full-face NME (\%), with lower values indicating better localization. STAR and VLMark use identical detector weights.}
\label{tab:crossdomain_300w_supervision}
\small
\begin{tabular}{@{}lrrr@{}}
\toprule
Method & ArtFace (160) & CariFace (1,560) & FSW (450) \\
\midrule
FoA, retrained on 300W & 6.39 & 9.19 & 5.17 \\
ArtFacePoints, retrained on 300W & 7.04 & 9.00 & 7.75 \\
SLPT & 4.69 & 8.94 & 4.42 \\
HR-noSA & 4.26 & 7.97 & 3.46 \\
STAR & 4.41 & 8.02 & 3.52 \\
\textbf{VLMark (STAR)} & \textbf{3.88} & \textbf{7.14} & \textbf{3.36} \\
\bottomrule
\end{tabular}
\end{table}

Among the methods in Table~\ref{tab:crossdomain_300w_supervision}, VLMark achieves the lowest NME on all three datasets.

\clearpage

\section{Implementation Details}
\subsection{Landmark Predictor}
\label{app:landmark-training}

The landmark predictor adapts Qwen3-VL-4B-Instruct to predict an ordered sequence of landmark coordinates from a face crop. For the 68-point experiments, we train the adapter on the 3,148 annotated faces in the 300W training split and use the same adapter on 300W, ArtFace, CariFace, and FSW. For the 29-point COFW evaluation, we train a separate adapter on the 1,345 COFW training faces, using each face in its original and mirrored orientations. The frozen STAR detector uses its released 300W weights for the 68-point experiments and its COFW weights for the 29-point experiment.

Both landmark adapters use LoRA with rank 32, alpha 64, and dropout 0.05. We use AdamW with zero weight decay, a batch size of one, four gradient accumulation steps, and trainer seed 42. The learning rate peaks at $1\times10^{-5}$ after a 3\% warmup and then decays linearly. For evaluation, we use the 68-point checkpoint saved at optimizer step 39,000 and the final 29-point checkpoint saved at step 13,460 (20 epochs).

Each coordinate pair contains two integers on a 0--1000 scale relative to the input crop. In the zero-based 300W order, indices 0--16 trace the jaw, 17--26 the brows, 27--35 the nose, 36--47 the eyes, and 48--67 the mouth. In the prompt template below, $L$ is the number of landmarks in the selected protocol.

\begin{promptbox}{VLM Landmark Prediction}
\small
\promptrole{SYSTEM}You are a facial landmark detection system.

\smallskip
\promptrole{USER}Locate the $L$ facial landmarks in the input image according to the specified landmark protocol. Output exactly $L$ points in the required order, using the format \texttt{x y} and separating consecutive points with \texttt{|}.
\end{promptbox}

\subsection{Facial-State Predictor}
\label{app:facial-state-training}

For each of the 200 distinct photographs from the 300W training split, we use one teacher-generated and manually curated facial-state annotation in a fixed eight-field JSON format. The eight fields describe head pose and crop status, rate risks related to appearance, boundary localization, and symmetry, identify difficult facial regions, and record the degree and types of facial shape exaggeration.

When the VLM and the expert disagree on the overall face shape, the facial-state prediction helps VLMark decide which internal facial regions to examine. For example, a \texttt{wide\_mouth} prediction nominates the mouth for refinement. VLMark then applies stronger guidance to the mouth only if the VLM and expert landmark predictions agree sufficiently within that region.

We fine-tune Qwen3-VL-4B-Instruct directly in a single LoRA stage on one NVIDIA GeForce RTX 4090 (24 GB), using rank 16, alpha 32, and dropout 0.05. We use the same AdamW settings, batch size, gradient accumulation, and trainer seed as in Appendix~\ref{app:landmark-training}. The learning rate starts at $2\times10^{-6}$ and decays linearly without warmup. The 300 optimizer steps cover six shuffled passes over the 200 training photographs. This training primarily aligns the model with the structured facial-state output format.

\begin{promptbox}{Facial-State Prediction}
\small
\promptrole{SYSTEM}Analyze a single face image, return JSON only, and describe its facial state without generating landmark coordinates.

\smallskip
\promptrole{USER}Report the facial and image conditions specified by the structured annotation schema.
\end{promptbox}

\clearpage
\section{Inference and Decoding}
\subsection{Obtaining and Aligning the Predictions}

The landmark VLM predicts each face in its original and horizontally mirrored views. We undo the view transforms, restore the landmark order after reflection, and aggregate valid predictions using the landmark-wise coordinate median. A prediction is valid when the parser recovers the required number of ordered coordinate pairs. If neither view is valid, the system returns the original specialist prediction.

The VLM and specialist predictions are mapped into a common coordinate frame for subsequent comparison and refinement. Final localization errors are evaluated in the original image frame.

\subsection{Constructing the Initial Prediction}
\label{app:initial-prediction}

We first construct a complete landmark prediction $B$, which serves as the starting point for subsequent refinement. Let $V$ denote the aggregated VLM prediction, $P_e$ the original specialist prediction, and $P_c$ the specialist prediction obtained from the decoding crop.

For the shared cross-domain STAR decoder, we measure disagreement $d_c$ between $P_c$ and $V$ as the mean distance between corresponding landmarks divided by the outer-eye distance in $P_c$. When $d_c \leq 0.055$, we apply weak heatmap-guided decoding. For $0.055 < d_c \leq 0.08$, we selectively blend the two predictions according to their global or regional agreement. For $d_c > 0.08$, we initialize $B$ from $V$. The resulting $B$ provides an initial coordinate for every landmark, including those not selected for subsequent refinement.

\subsection{Selecting Regions for Refinement}
\label{app:region-selection}

We next select landmarks for further refinement using the whole-face disagreement between $P_e$ and $V$. In the shared cross-domain configuration, we retain $B$ when this disagreement is below 0.06. Otherwise, the jawline is selected for refinement.

For faces that reach the whole-face threshold, the facial-state predictor nominates potentially difficult internal regions from the predicted deformation types. We refine a nominated region only if its regional disagreement is at most 0.06, so that the VLM prior and the specialist agree on the feature's approximate location before stronger guidance is applied. In the 300W source-domain configuration, jawline refinement additionally requires regional disagreement of at most 0.12. These rules produce a set of selected landmark indices $S$.

% A longtable keeps the algorithm number and repeats its heading across page breaks.
\begingroup
\small
\renewcommand{\LTcaptype}{algorithm}
\setlength{\LTpre}{6pt}
\setlength{\LTpost}{6pt}
\setcounter{pseudoline}{0}
\begin{longtable}{@{}r@{\hspace{0.6em}}p{\dimexpr\linewidth-2em\relax}@{}}
\toprule
\multicolumn{2}{@{}l@{}}{\textbf{Algorithm~\thealgorithm} Initial landmark prediction and region selection (68-point protocol)\label{alg:vlmark_observation}}\\
\midrule
\multicolumn{2}{@{}p{\linewidth}@{}}{\textbf{Require:} Original specialist prediction $P_e$, two-view VLM geometry $V$, facial-state record, and fixed routing settings. The heatmap interface also supplies $P_c$ and $H_c$.}\\
\multicolumn{2}{@{}p{\linewidth}@{}}{\textbf{Ensure:} Initial coordinates $B$ and selected landmark indices $S$}\\
\endfirsthead
\toprule
\multicolumn{2}{@{}l@{}}{\textbf{Algorithm~\thealgorithm} (continued)}\\
\midrule
\endhead
\bottomrule
\endfoot
\pseudoline{0}{\textbf{if} no valid VLM geometry is available \textbf{then}}
  \pseudoline{1}{\textbf{return} $(P_e,\varnothing)$}
\pseudoline{0}{\textbf{end if}}
\pseudoline{0}{$S\leftarrow\varnothing$}
\pseudoline{0}{\textbf{if} using the heatmap interface \textbf{then}}
  \pseudoline{1}{\textbf{if} using the shared cross-domain decoder \textbf{then}}
    \pseudoline{2}{$d_c\leftarrow D(P_c,V)$}
    \pseudoline{2}{\textbf{if} $d_c\leq0.055$ \textbf{then}}
      \pseudoline{3}{$B\leftarrow$ weak heatmap update using $P_c$, $V$, and $H_c$ (Appendix~\ref{app:initial-prediction})}
    \pseudoline{2}{\textbf{else if} $d_c\leq0.08$ \textbf{then}}
      \pseudoline{3}{$B\leftarrow P_c$}
      \pseudoline{3}{\textbf{if} $d_c\leq0.07$ \textbf{then} $B\leftarrow0.8B+0.2V$}
      \pseudoline{3}{\textbf{for} $G$ in $[\mathrm{jaw},\mathrm{brows}]$ \textbf{do}}
        \pseudoline{4}{\textbf{if} $D_G(P_c,V)\leq0.10$ \textbf{then} $B_G\leftarrow0.8B_G+0.2V_G$}
      \pseudoline{3}{\textbf{end for}}
    \pseudoline{2}{\textbf{else}}
      \pseudoline{3}{$B\leftarrow V$}
    \pseudoline{2}{\textbf{end if}}
  \pseudoline{1}{\textbf{else}}
    \pseudoline{2}{$B\leftarrow$ initial prediction from the source-domain configuration}
  \pseudoline{1}{\textbf{end if}}
  \pseudoline{1}{\textbf{if} $D(P_e,V)\geq0.06$ \textbf{then}}
    \pseudoline{2}{Add the jaw indices to $S$ (on 300W, only if $D_{\mathrm{jaw}}(P_e,V)\leq0.12$).}
    \pseudoline{2}{\textbf{for} each internal region $G$ nominated by a predicted deformation type \textbf{do}}
      \pseudoline{3}{\textbf{if} $D_G(P_e,V)\leq0.06$ \textbf{then} $S\leftarrow S\cup G$}
    \pseudoline{2}{\textbf{end for}}
  \pseudoline{1}{\textbf{end if}}
\pseudoline{0}{\textbf{else}}
  \pseudoline{1}{$B\leftarrow P_e$}
  \pseudoline{1}{\textbf{for} $(G,\tau)$ in $[(\text{whole face},0.07),(\mathrm{jaw},0.10),(\mathrm{brows},0.10)]$ \textbf{do}}
    \pseudoline{2}{Choose $U$ minimizing $D_G(P_e,U)$ among $V$ and, if available, the all-view estimate.}
    \pseudoline{2}{\textbf{if} $D_G(P_e,U)\leq\tau$ \textbf{then} $B_G\leftarrow0.8B_G+0.2U_G$}
  \pseudoline{1}{\textbf{end for}}
  \pseudoline{1}{\textbf{if} using CFW-SLPT and $D(P_e,V)\geq0.04$ \textbf{then}}
    \pseudoline{2}{$S\leftarrow$ jaw, brow, and nose indices}
  \pseudoline{1}{\textbf{else if} using MDFLD \textbf{then}}
    \pseudoline{2}{$S\leftarrow$ jaw and brow indices}
  \pseudoline{1}{\textbf{end if}}
\pseudoline{0}{\textbf{end if}}
\pseudoline{0}{\textbf{return} $(B,S)$}
\end{longtable}
\endgroup

\subsection{Decoding and Updating Selected Landmarks}
\label{app:landmark-decoding}

The final prediction is initialized from $B$, and only landmarks in $S$ are updated. For heatmap-based experts, we center the spatial prior at the VLM prediction and the support window at the original specialist prediction, both mapped into the decoding crop by $T_c$. Within this window, the prior weights the expert heatmap. Jawline landmarks use normal and tangential scales of 5 and 10 crop pixels with a support radius of 32 crop pixels. Internal landmarks use an isotropic scale of 5 crop pixels with a support radius of 24 crop pixels. The prior weight is 0.7. We decode each refined coordinate as the weighted mean location and fall back to the corresponding specialist prediction if decoding is degenerate.

For coordinate-based experts, we decompose $B_i-P_{e,i}$ along the local contour normal and tangent, scale each component once, and add the resulting displacement to $P_{e,i}$.

\begin{algorithm}[htbp]
\small
\caption{Direction-aware decoding of selected landmarks}
\label{alg:vlmark_grounding}
\begin{algorithmic}[1]
\REQUIRE $B$ and $S$ from Algorithm~\ref{alg:vlmark_observation}, specialist coordinates $P_e$, and VLM geometry $V$. The heatmap interface supplies $H_c$ and $T_c$. The coordinate interface supplies weights $\lambda_n$ and $\lambda_t$.
\ENSURE Final coordinates $P_{\mathrm{out}}$ in the original image frame
\STATE $P_{\mathrm{out}}\leftarrow B$
\FOR{each $i\in S$}
  \IF{using the heatmap interface}
    \STATE Center the prior at $T_c(V_i)$ and the support window at $T_c(P_{e,i})$.
    \STATE Weight the stabilized nonnegative response in $H_{c,i}$ by the prior inside the window.
    \IF{decoding is degenerate}
      \STATE $P_{\mathrm{out},i}\leftarrow P_{e,i}$
    \ELSE
      \STATE $P_{\mathrm{out},i}\leftarrow T_c^{-1}(\text{weighted mean of crop pixel coordinates})$
    \ENDIF
  \ELSE
    \STATE $(n,t)\leftarrow$ unit normal and tangent to the contour of $P_e$ at landmark $i$
    \STATE $\delta\leftarrow B_i-P_{e,i}$
    \STATE $P_{\mathrm{out},i}\leftarrow P_{e,i}+\lambda_n(\delta\cdot n)n+\lambda_t(\delta\cdot t)t$
  \ENDIF
\ENDFOR
\RETURN $P_{\mathrm{out}}$
\end{algorithmic}
\end{algorithm}
\FloatBarrier

\subsection{Parameter Selection and Sensitivity}
\label{app:decoder-sensitivity}

We varied the whole-face disagreement threshold and the jaw prior weight on a development set of 50 WikiArt-stylized face crops from the 300W training split.

We measured full-face NME on 160 ArtFace and 1,560 CariFace test faces while varying one of seven decoder parameters at a time. Testing one value below and one above each default gave 15 configurations per dataset, including the shared default (Table~\ref{tab:decoder-sensitivity}).

\begin{table}[htbp]
\centering
\caption{Sensitivity of full-face NME to individual decoder settings. Each row lists the low, default, and high settings and their full-face NME in the same order. Bold marks the default.}
\label{tab:decoder-sensitivity}
\small
\setlength{\tabcolsep}{3pt}
\renewcommand{\arraystretch}{1.12}
\begin{tabularx}{\linewidth}{@{}>{\raggedright\arraybackslash}Xccc@{}}
\toprule
Parameter varied & Parameter values & ArtFace NME (\%) $\downarrow$ & CariFace NME (\%) $\downarrow$ \\
\midrule
Initial heatmap-update threshold & 0.045\,/\,\textbf{0.055}\,/\,0.065 & 3.8906\,/\,\textbf{3.8817}\,/\,3.8912 & 7.1344\,/\,\textbf{7.1352}\,/\,7.1380 \\
Initial coordinate-blending threshold & 0.07\,/\,\textbf{0.08}\,/\,0.09 & 3.8817\,/\,\textbf{3.8817}\,/\,3.8985 & 7.1220\,/\,\textbf{7.1352}\,/\,7.1581 \\
Whole-face threshold for strong guidance & 0.04\,/\,\textbf{0.06}\,/\,0.08 & 3.8941\,/\,\textbf{3.8817}\,/\,3.8985 & 7.1466\,/\,\textbf{7.1352}\,/\,7.1552 \\
Internal-region agreement threshold & 0.04\,/\,\textbf{0.06}\,/\,0.08 & 3.8913\,/\,\textbf{3.8817}\,/\,3.8778 & 7.1403\,/\,\textbf{7.1352}\,/\,7.1237 \\
Initial anchor weight & 0.24\,/\,\textbf{0.34}\,/\,0.44 & 3.9079\,/\,\textbf{3.8817}\,/\,3.8753 & 7.1547\,/\,\textbf{7.1352}\,/\,7.1275 \\
Local heatmap refinement weight & 0.025\,/\,\textbf{0.05}\,/\,0.1 & 3.8821\,/\,\textbf{3.8817}\,/\,3.8814 & 7.1341\,/\,\textbf{7.1352}\,/\,7.1377 \\
Shared jaw and internal-region prior weight & 0.5\,/\,\textbf{0.7}\,/\,0.9 & 3.8781\,/\,\textbf{3.8817}\,/\,3.8875 & 7.1457\,/\,\textbf{7.1352}\,/\,7.1314 \\
\bottomrule
\end{tabularx}
\end{table}

The default configuration yielded 3.8817\% NME on ArtFace and 7.1352\% on CariFace. On ArtFace, reducing the initial anchor weight from 0.34 to 0.24 produced the largest change from the default (+0.026 percentage points). On CariFace, the largest change came from raising the coordinate-blending threshold from 0.08 to 0.09 (+0.023 points).

\FloatBarrier

\section{Analysis of VLM-Guided Landmark Localization}

\subsection{VLM Landmark Geometry under Domain Shift}

\begin{figure}[H]
\centering
\includegraphics[width=0.65\linewidth]{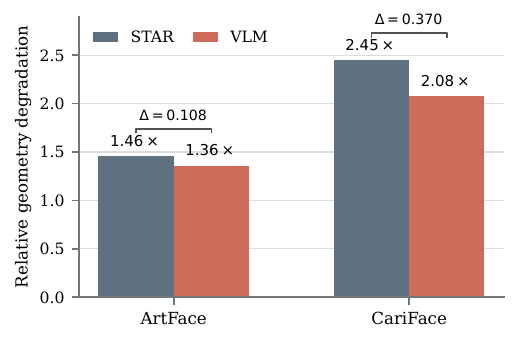}
\caption{Ratio of similarity-aligned landmark error on each target dataset to the same model's error on 300W.}
\label{fig:aligned-geometry-transfer}
\end{figure}

Raw landmark error reflects both the placement of a face in the image and the relative configuration of its features. To measure the latter, we fit an orientation-preserving similarity transform between each prediction and its ground truth. We then average the aligned landmark distances and normalize by the ground-truth centroid size. Relative to each model's own aligned error on 300W, the error rises by a factor of 1.36 for the VLM and 1.46 for STAR on ArtFace, and by 2.08 and 2.45 on CariFace (Figure~\ref{fig:aligned-geometry-transfer}). On both target datasets, the VLM shows a smaller proportional increase in aligned shape error than STAR, suggesting that its predicted landmark geometry is less sensitive to domain shift.

To test whether a 300W-trained landmark detector can guide STAR as effectively as the VLM, we replace the VLM landmark predictions with those from SLPT while keeping the facial-state predictor and STAR decoder fixed. Full-face NME increases from 3.884 to 4.108 on ArtFace and from 7.118 to 8.383 on CariFace. These results suggest that VLM landmarks provide more effective geometric guidance for STAR than SLPT landmarks, particularly on caricatured faces.

\subsection{Facial-State-Guided Refinement of Internal Landmarks}
\label{app:internal-region-refinement}

We examine the effect of the final internal-region refinement while keeping the jawline prediction and selected regions fixed. For local NME, we average landmark errors within each updated face and then average across updated faces. Full-face NME includes all landmarks across the complete test set.

Under the shared Table~\ref{tab:ablation}(b) decoder, internal refinement reduces local NME by 8.79\% on ArtFace and 1.15\% on CariFace, corresponding to full-face improvements of 0.012 and 0.005 NME points. The dataset-specific configuration uses the same 300-step facial-state predictor with different pre-refinement predictions. No internal regions are updated on 300W.

\begin{table}[!htbp]
\centering
\caption{Full-face and selected-landmark NME (\%) with internal-region refinement off and on. Relative local reduction is computed over the selected landmarks.}
\label{tab:internal-region-refinement}
\small
\setlength{\tabcolsep}{2pt}
\renewcommand{\arraystretch}{1.12}
\begin{tabular*}{\linewidth}{@{\extracolsep{\fill}}llcccc@{}}
\toprule
\shortstack[l]{Decoding\\configuration} & Test set & \shortstack{Faces with an\\internal update} & \shortstack{Full-face NME\\off $\to$ on} & \shortstack{Selected-landmark\\NME, off $\to$ on} & \shortstack{Relative local\\reduction} \\
\midrule
\shortstack[l]{Shared\\(Tables~\ref{tab:crossdomain} and~\ref{tab:ablation}b)} & ArtFace & 14 of 160 & $3.8937\to3.8817$ & $4.5874\to4.1840$ & 8.79\% \\
\shortstack[l]{Shared\\(Tables~\ref{tab:crossdomain} and~\ref{tab:ablation}b)} & CariFace & 332 of 1,560 & $7.1400\to7.1352$ & $5.8806\to5.8128$ & 1.15\% \\
\addlinespace[2pt]
Dataset-specific & ArtFace & 14 of 160 & $3.8937\to3.8825$ & $4.5717\to4.1840$ & 8.48\% \\
Dataset-specific & CariFace & 332 of 1,560 & $7.1341\to7.1180$ & $5.9510\to5.8128$ & 2.32\% \\
\bottomrule
\end{tabular*}
\end{table}

\subsection{VLMark's Localization Gains by Facial Region}

\begin{figure}[!htbp]
\centering
\includegraphics[width=0.75\linewidth]{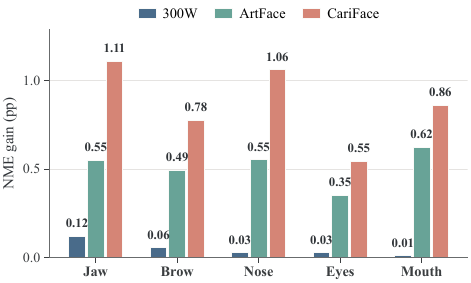}
\caption{Regional NME gains of VLMark over the frozen detector (percentage points).}
\label{fig:regional-gains}
\end{figure}

Figure~\ref{fig:regional-gains} compares the frozen detector with VLMark using the same predictions as Tables~\ref{tab:source_domain} and~\ref{tab:crossdomain}. On 300W, the largest reduction is 0.12 points on the jaw, and reductions in internal regions are at most 0.06 points. On ArtFace, the reductions range from 0.35 points around the eyes to 0.62 points at the mouth. On CariFace, the jaw and nose show the largest reductions, at 1.11 and 1.06 points, respectively. This comparison measures the overall effect of VLMark, while Appendix~\ref{app:internal-region-refinement} isolates the final internal-region update.

\FloatBarrier

\section{Generalization and Computational Cost}

\subsection{Compatibility Across Landmark Experts}

We evaluate three landmark experts on ArtFace and CariFace (Table~\ref{tab:expert_compatibility}). STAR provides heatmaps for local decoding. CFW-SLPT~\citep{liang2024cfw} and MDFLD~\citep{li2024multidomain} provide coordinates that VLMark updates in the local contour frame. Within each pair, the base and guided predictions use the same expert weights, test faces, crops, and scoring procedure. These compatibility runs retain their original expert-specific settings. Training resources also differ across experts, including the target labels and synthetic data used by MDFLD. The paired changes quantify the benefit of guidance for each expert under its own configuration.

\begin{table}[H]
\centering
\caption{Full-face NME (\%) for each expert before and after VLMark guidance.}
\label{tab:expert_compatibility}
\small
\renewcommand{\arraystretch}{1.07}
\begin{tabular*}{\linewidth}{@{\extracolsep{\fill}}lcc@{}}
\toprule
Expert & ArtFace (base $\to$ guided) & CariFace (base $\to$ guided) \\
\midrule
STAR & $4.41\rightarrow\mathbf{3.88}$ & $8.02\rightarrow\mathbf{7.12}$ \\
CFW-SLPT & $3.97\rightarrow\mathbf{3.76}$ & $8.70\rightarrow\mathbf{8.51}$ \\
MDFLD & $3.08\rightarrow\mathbf{2.91}$ & $6.66\rightarrow\mathbf{6.45}$ \\
\bottomrule
\end{tabular*}
\end{table}

\begin{figure}[!htbp]
\centering
\includegraphics[width=0.9\linewidth]{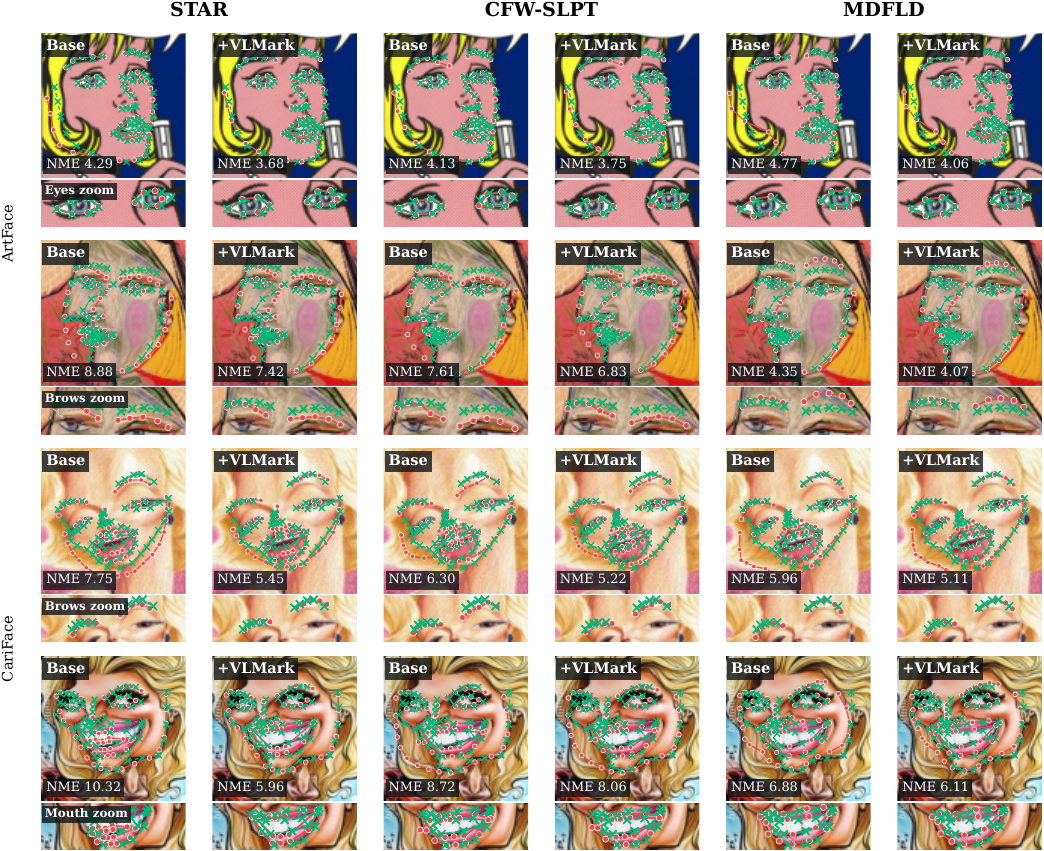}
\caption{Compatibility across three landmark experts on ArtFace and CariFace. Red and green denote prediction and ground truth.}
\label{fig:expert_compatibility}
\end{figure}

Figure~\ref{fig:expert_compatibility} places all three experts on the same two example crops per target domain, allowing direct inspection of the changes for each expert.

In a separate experiment, we apply VLMark to the released 300W HR-noSA detector using its expert-specific heatmap decoder. With the detector weights fixed, guidance reduces full-face NME from 4.257 to 3.817 on ArtFace, from 7.974 to 7.020 on CariFace, and from 3.461 to 3.350 on FSW.
On the 689-image 300W test set, VLMark also reduces HR-noSA's NME from 2.857\% to 2.804\%.

\FloatBarrier

\subsection{Inference Cost}

We measured end-to-end inference on one RTX 4090 using six ArtFace test faces selected in advance, after model loading and warmup. For each face, the two geometry views were processed in one batch, followed by facial-state generation and specialist decoding. The archived timing run used a shared Qwen backbone with an earlier facial-state adapter. Counting the shared backbone once, VLMark has 4.55B parameters in total, compared with 17.07M for STAR alone. VLMark took 40.30 seconds per face on average, compared with 0.0315 seconds for STAR alone. Peak allocated GPU memory was 9.07 GiB for VLMark and 0.116 GiB for STAR. Geometry generation accounted for 35.57 seconds per face, facial-state generation for 4.66 seconds, and downstream processing for 0.058 seconds. These measurements describe this six-face, warm-resident configuration.

\section{Additional Qualitative Examples}

\subsection{Expert, VLM, and VLMark Predictions Across Domains}

\begin{figure}[!htbp]
\centering
\includegraphics[width=\linewidth]{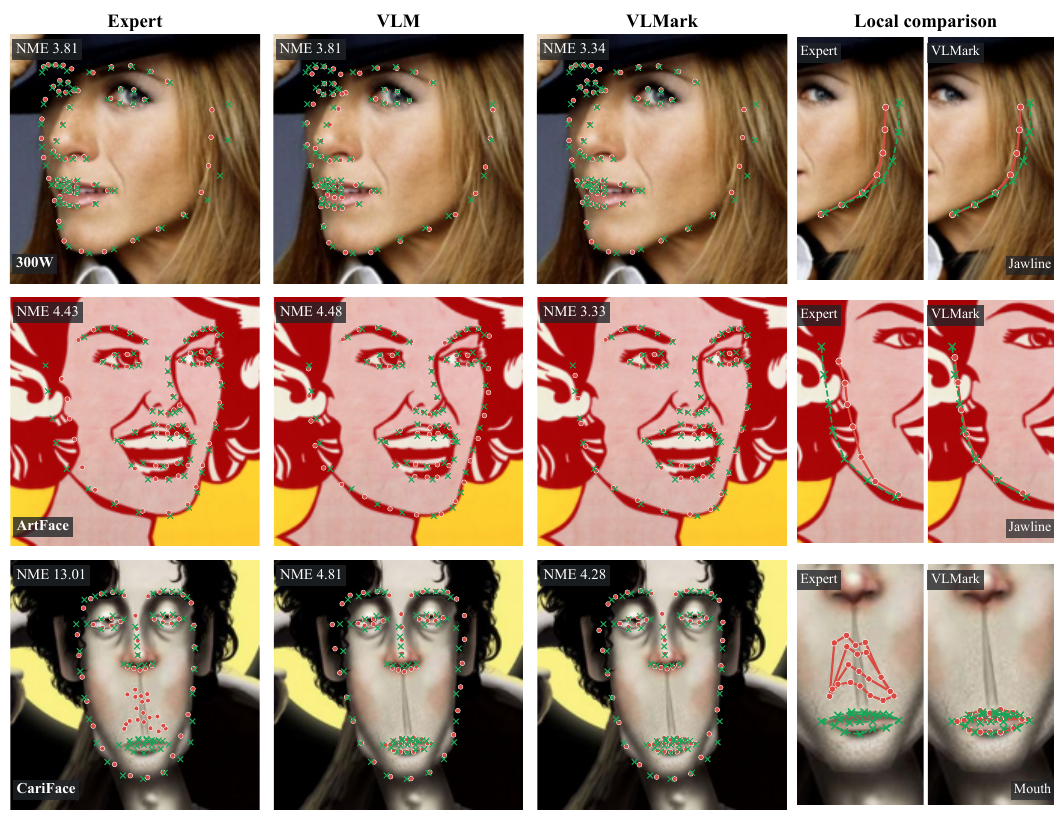}
\caption{STAR, aggregated VLM, and VLMark predictions across three domains. Red circles and green crosses denote prediction and ground truth; labels report full-face NME (\%).}
\label{fig:three_domain_qualitative}
\end{figure}

Figure~\ref{fig:three_domain_qualitative} shows STAR, the aggregated VLM prediction, and VLMark on one face each from 300W, ArtFace, and CariFace. The 300W example shows a modest correction where STAR already places most landmarks accurately. In the ArtFace example, the VLM supplies the coarse contour while the specialist localizes it against the painted boundary. In the CariFace example, the VLM places the mouth closer to its annotated shape, and the grounded prediction retains this correction. In the mouth enlargement, several lip landmarks still lie off their annotated positions despite the reduction in full-face NME from 13.01 to 4.28.

\clearpage

\subsection{Localization under Occlusion}

\begin{figure}[!htbp]
\centering
\includegraphics[width=\linewidth]{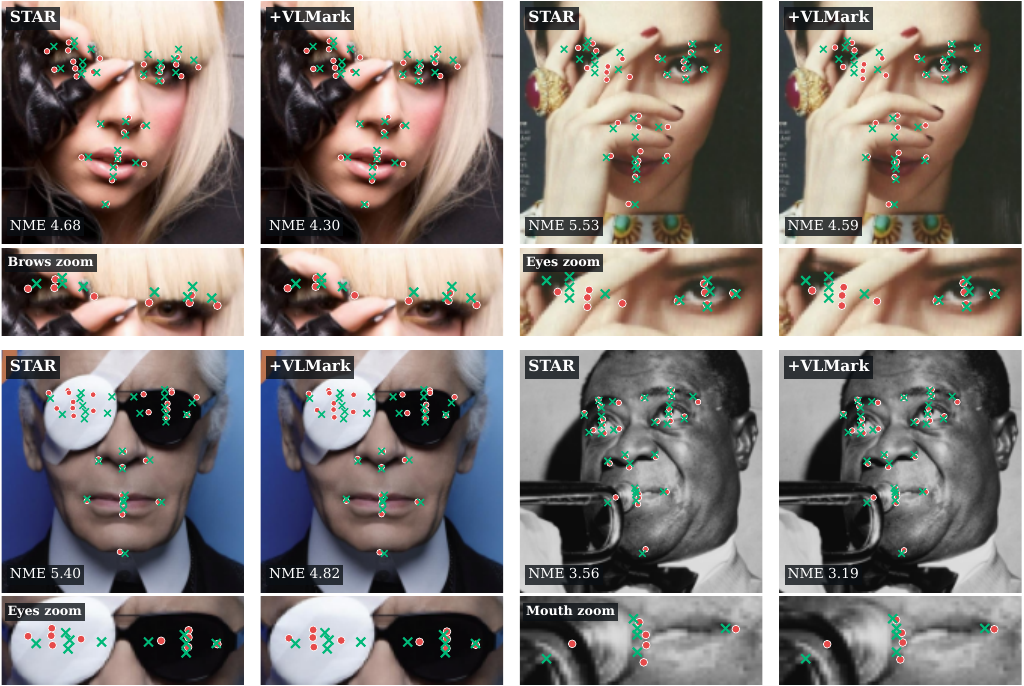}
\caption{STAR and VLMark predictions on occluded COFW faces. Red circles and green crosses denote prediction and ground truth; labels report outer-eye NME (\%).}
\label{fig:cofw_qualitative}
\end{figure}

The COFW examples in Figure~\ref{fig:cofw_qualitative} include a hand covering part of the face, accessories obscuring the eyes, and an object crossing the mouth. The enlarged crops show where the predictions move along partially visible brow, eye, and lip boundaries. For the four illustrated faces, outer-eye NME changes from 4.68 to 4.30, 5.53 to 4.59, 5.40 to 4.82, and 3.56 to 3.19, respectively. Across all 507 test faces, the corresponding mean is 3.21 for STAR and 3.16 for VLMark.

\FloatBarrier

\end{document}